\documentclass[10pt,twocolumn,letterpaper]{article}
\usepackage[pagenumbers]{cvpr}

\usepackage{cuted} 

\usepackage{currfile} 

\usepackage{caption} 

\usepackage{booktabs}
\usepackage{amsmath,amssymb}
\usepackage{graphicx}
\definecolor{cvprblue}{rgb}{0.21,0.49,0.74}
\usepackage[pagebackref,breaklinks,colorlinks,allcolors=cvprblue]{hyperref}
\newcommand{\pithree}{$\pi^3$}
\newcommand{\fail}[1]{\underline{#1}}
\title{Pictorial Bias in Two-View Feed-Forward 3D Reconstruction}

\author{Yuhe Hu\textsuperscript{1}\qquad Aizierjiang Aiersilan\textsuperscript{2}\qquad Shao-Jun Xia\textsuperscript{1}\qquad Qingpo Wuwu\textsuperscript{3}\\
\textsuperscript{1}Duke University\qquad \textsuperscript{2}George Washington University\qquad \textsuperscript{3}Imperial College London}

\begin{document}
\maketitle

\begin{abstract}
Feed-forward 3D reconstruction models estimate depth and cameras from multiple images. Their depth predictions may draw on both the appearance of individual images and geometric evidence across views. We measure these contributions by changing a scene's depth variation while keeping its reference image fixed. Across five models and three datasets, two-view predictions largely retain the depth suggested by the image, even when the underlying surface is flat. This weak response to geometry persists with known camera intrinsics and with a camera arrangement that removes focal-length ambiguity. On that arrangement, response slopes range from 0.02 to 0.11, compared with 1 for perfect recovery. An uncalibrated classical pipeline recovers the altered relief from the same images. On the orbit rig, camera errors change systematically with relief, consistent with a first-order bas-relief account. True poses and additional views help some models. With eight views and true poses, Depth Anything~3 tracks most relief changes on two datasets. Our experiments show that pictured content can dominate depth predictions despite available geometric evidence. They also provide a controlled way to measure when additional information reduces this bias.
\end{abstract}

\section{Introduction}
\label{sec:intro}

Feed-forward 3D reconstruction models estimate scene shape and camera poses from a few images~\cite{dust3r,vggt,pi3,mapanything,da3}. An accurate reconstruction, however, does not tell us how a model inferred that shape. It may rely on cues within each image, such as perspective and familiar object shapes. It may also use parallax, the way scene points shift relative to one another when viewed from different positions. In ordinary photographs, these cues usually agree. We test how much each contributes to predicted depth by creating images in which they disagree.

Starting from an RGB-D frame, we render scenes with different amounts of depth variation. One has the source geometry, another is flat like a poster, and others have reduced or exaggerated depth. All produce the same first image. A second camera sees a different image for each geometry (Figure~\ref{fig:stimuli}). We give each pair to a reconstruction model and measure how much its predicted depth changes. This varies the geometric evidence while keeping the pictured scene in the first image fixed.

Across five models and three held-out datasets, predicted depth changes little. Even the flat version often retains the pictured depth. Texture-swap and shuffled-texture tests support this dependence on appearance (Section~\ref{sec:nopicture}).

We test whether camera uncertainty explains this behavior. Our initial camera arrangement is ambiguous when focal length is unknown. We therefore repeat the experiment with an arrangement that removes this ambiguity, and supply known intrinsics to models that accept them. Predictions still change little with geometry. On the second arrangement, a classical pipeline estimates focal length and recovers the altered depth from the same images (Section~\ref{sec:given}).

Visual illusions already expose failures in monocular, stereo and multi-view depth estimation~\cite{stereoanywhere,illusion3d,mirage}. Our contribution is a controlled measurement of how reconstructed relief changes when physical geometry varies but the reference image stays fixed. We measure depth and camera responses together, test whether camera ambiguity explains the result, and identify when extra views or true poses improve recovery. This output-level test complements evidence that these models encode geometry internally~\cite{bratulic2025}. The main findings are:
\begin{enumerate}
  \item \textbf{Depth predictions remain tied to pictured content.} Across the tested two-view conditions, large changes in physical depth produce small changes in predicted depth, including when focal-length ambiguity is removed.
  \item \textbf{Camera estimates also respond to the conflict.} On the orbit rig, camera errors vary systematically with the imposed depth change (Figure~\ref{fig:response}). This pattern is less consistent on the second camera arrangement.
  \item \textbf{More information helps some models.} Supplying true poses and additional views improves depth recovery. With eight views and true poses, Depth Anything~3 tracks most depth changes on 7-Scenes and TUM (Table~\ref{tab:given}).
\end{enumerate}

The bias has limits. Real photographs of posters often yield nearly planar reconstructions. Section~\ref{sec:method} describes the preregistered protocol.

\section{Related work}
\label{sec:related}

\paragraph{Feed-forward reconstruction.} DUSt3R~\cite{dust3r} regresses point maps for image pairs. VGGT~\cite{vggt} predicts cameras, depth and points for many views with alternating frame and global attention. \pithree{}~\cite{pi3} removes the reference view. MapAnything~\cite{mapanything} adds optional geometric inputs and metric output. Depth Anything~3~\cite{da3} predicts depth and rays from a plain transformer. These models combine learned image features with information across views.

\paragraph{Geometry in representations and outputs.} Bratuli\'c \etal~\cite{bratulic2025} find epipolar geometry in intermediate features of DUSt3R, VGGT and Depth Anything~3. Attention interventions link this geometry to correspondence matching, while input perturbations expose learned priors. Our output-sensitivity experiment asks a complementary question. Does predicted relief track a controlled change in physical depth? A model can encode correspondences yet change its output depth little, so our results do not imply an absence of geometric representations. Viewpoint-span~\cite{widerviews} and confidence~\cite{vggtknow} studies examine other failure conditions.

\paragraph{Illusions and monocular priors.} Monocular models can rely on image position as a depth cue~\cite{vandijk2019}. More recent work directly studies conflicts between appearance and geometry. Stereo Anywhere~\cite{stereoanywhere} combines stereo matching with monocular priors and introduces MonoTrap to test perspective illusions. Yao \etal~\cite{illusion3d} evaluate monocular, binocular and multi-view methods on synthetic and real illusions, and propose vision-language-guided depth fusion. The 3D Mirage~\cite{mirage} measures spurious structure on real illusion surfaces and sensitivity to surrounding context. These studies establish that illusion-induced depth errors occur. Our study measures the response across a family of relief changes with a fixed reference image, exact rendered geometry and a classical control on the same pairs. The calibrated and non-singular-rig tests address whether weak responses can be explained by camera ambiguity. We evaluate existing reconstruction models rather than propose an illusion-correction method.

\paragraph{Cue combination.} In human vision, cue weights are measured by perturbing one cue and recording the shift of the percept~\cite{landy1995,ernst2002,julesz1960}. Related experiments separated texture from shape in classifiers~\cite{geirhos2019} and image-plane cues from depth in vision-language models~\cite{zou2026}.

\section{Method}
\label{sec:method}

\begin{figure*}[t]
\centering
\includegraphics[width=0.64\linewidth]{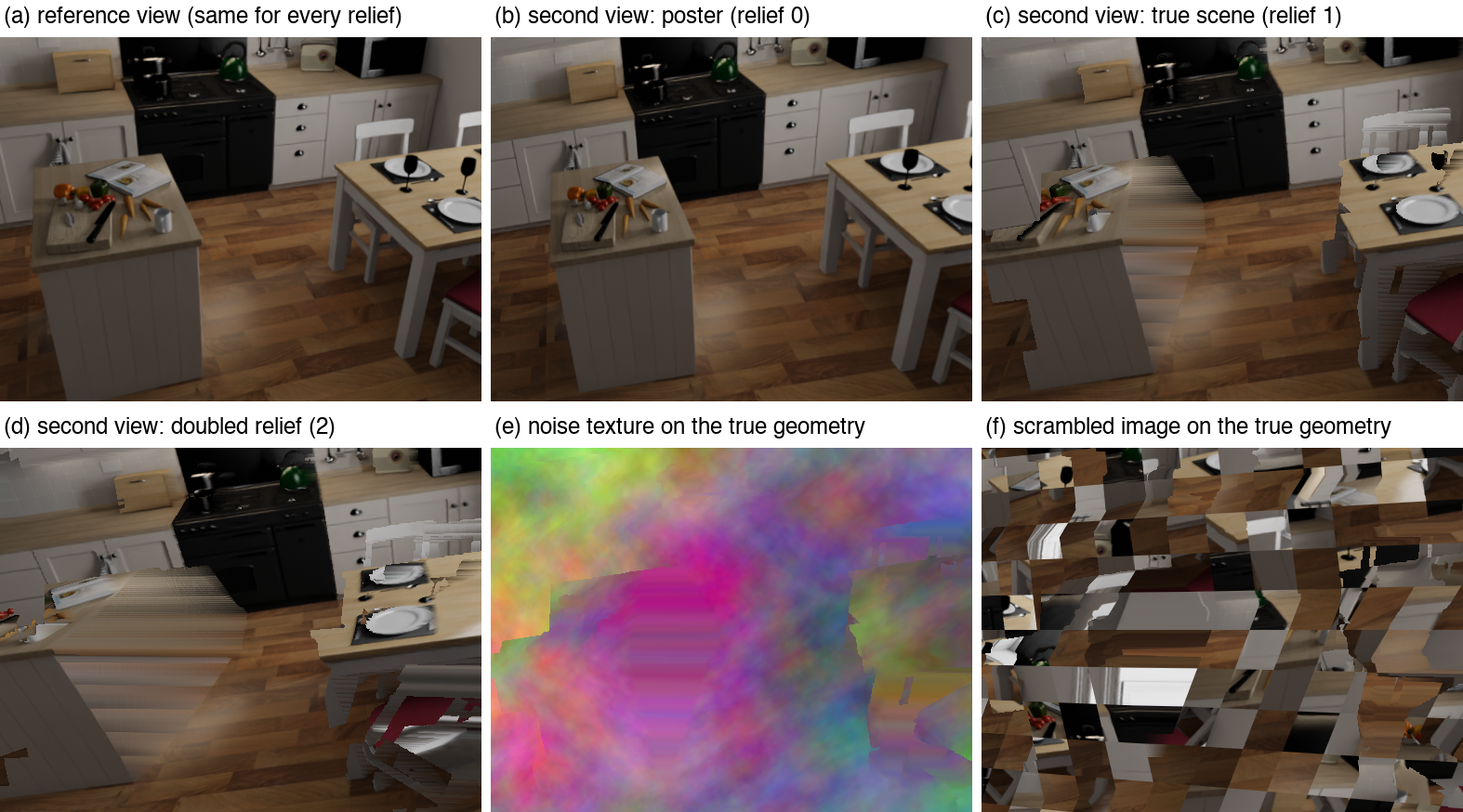}
\caption{\textbf{One reference image, several scenes.} A development frame rendered at different reliefs. (a) The fixed reference image. (b--d) Second views at $16^\circ$ for flat, true and doubled relief. Stretched depth-edge pixels in (c,d) are excluded from all fits. (e,f) True geometry with noise or shuffled-block texture.}
\label{fig:stimuli}
\end{figure*}

\paragraph{Stimuli.} A source frame gives an image, a depth map $z(u,v)$ and a focal length. We treat it as a continuous textured surface and rescale its relief about the median depth $\bar z$ of the part the reference view sees,
\begin{equation}
  z_\alpha(u,v) \;=\; \bar z \,\bigl(z(u,v)/\bar z\bigr)^{\alpha}.
  \label{eq:relief}
\end{equation}
The power law keeps depth positive for every $\alpha$ and is linear in log depth. Target views are rendered by marching each camera ray to its first intersection with the surface $z_\alpha$ (uniform steps in inverse depth, then bisection), which handles occlusion and returns, for every target pixel, the source pixel it sees and hence its exact 3D position in every member of the family. For $\alpha\le1$ the rendered points agree with the surface to a median below 1\,mm. The reference camera stays at the source pose. The other $N-1$ cameras lie at angle $\theta$ about the pivot $(0,0,\bar z)$, equally spaced in azimuth and looking at the pivot. Views are $518\times392$ pixels with a field of view 1.3 times narrower than the source frame, so that orbiting cameras stay inside it. Because the surface is continuous, it stretches across depth edges when seen from the side (Figure~\ref{fig:stimuli}c,d). The stretched surface is the scene by construction, with exact ground truth, but it does not look like a real one, so pixels whose source footprint falls below a fifth of the nominal one are excluded from every fit. They are 6\% (NRGBD, TUM) and 9\% (7-Scenes) of the added view at $\alpha=1$, $\theta=16^\circ$, and none for the poster.

\paragraph{Conditions.} \emph{Relief}: $\alpha\in\{0,0.5,1,1.5,2\}$, $\theta\in\{4^\circ,16^\circ\}$, $N\in\{2,8\}$. \emph{Uninformative texture}: the true geometry ($\alpha=1$) carrying smooth fractal colour noise, or the source image with its $40$-pixel blocks shuffled (Figure~\ref{fig:stimuli}e,f). Both keep matchable detail and remove the scene layout. \emph{Swap}: the geometry of one frame textured with the image of a frame from another scene. \emph{Local conflict}: the relief is altered only inside a central rectangle covering 40\% of the view, so the true surround constrains the cameras. \emph{Rotation only}: added views turn about the camera centre by $6^\circ$ and carry no parallax. \emph{Single image}: the reference alone. \emph{Given cameras} (Section~\ref{sec:given}): the true intrinsics, or intrinsics and poses, passed to the models that accept them (MapAnything, \pithree{}-X, Depth Anything~3). \emph{Framed poster} (Section~\ref{sec:frame}): a central rectangle is the picture, surrounded by a dark frame and a textured wall in the plane of its nearest point; $\alpha=0$ is a flat picture on the wall and $\alpha=1$ the true scene seen as through a window.

\paragraph{Measures.} Let $\hat z$ be the predicted depth of the reference view in its own predicted camera frame. The \emph{relief gain} $g$ is the slope of a Huber-weighted regression of $\log\hat z$ on $\log z$ over valid pixels. It is invariant to the unknown scale of the prediction, and by Eq.~\eqref{eq:relief} a prediction equal to the scene of relief $\beta$ has $g=\beta$ exactly. The \emph{parallax weight} $w$ of a source frame is the least-squares slope of $g$ on $\alpha$ over the five reliefs. It equals 1 for an observer that recovers the imposed relief and 0 when fitted relief does not change with $\alpha$. We call this slope a parallax weight as an operational measure of output sensitivity. It does not identify an internal cue-combination mechanism. For the swap condition we regress $\log\hat z$ on the log depths of both scenes and report the two coefficients. For the cameras we report the rotation error of the predicted relative pose and the \emph{baseline ratio}. The latter is predicted translation over predicted scene depth, divided by the true value.

\paragraph{Reading the response.} A small $w$ alone does not establish pictorial bias. A constant or unrelated depth map could also have zero slope. We therefore read $w$ together with gain near the pictured relief, the texture-swap test, and recovery by the classical control. Only the reference image is fixed across reliefs; appearance and occlusion in the other views necessarily change. The slope measures sensitivity to this intervention, not an isolated internal cue weight.

\paragraph{Two reference observers.} For small $\theta$ the image displacement of a point with log depth $\ell=\log(z/\bar z)$ between the reference and an orbit view is $u\simeq f\theta\,(\bar z/z-1)$. In the scene of relief $\alpha$ this is $u\simeq -f\theta\,\alpha\,\ell$ to first order in $\ell$. An observer that holds the relief at gain $g$ and is free to choose a translation $T'$ and rotation $\theta'$ predicts $u'\simeq f\,(T'/\bar z)(1-g\ell)-f\theta'$, which matches the observed motion for all $\ell$ when
\begin{equation}
  \frac{T'}{\bar z\,\theta}=\frac{\alpha}{g},\qquad |\theta'-\theta|=\Bigl|1-\frac{\alpha}{g}\Bigr|\,\theta .
  \label{eq:basrelief}
\end{equation}
This is the bas-relief ambiguity~\cite{belhumeur1999,szeliski1997}. To first order, the images fix only the product of relief and baseline. A \emph{picture-following} observer ($g=1$ for every $\alpha$) therefore reports a baseline ratio of $\alpha$ and a rotation error of $|1-\alpha|\theta$. A \emph{triangulating} observer reports gain $\alpha$, ratio 1 and no rotation error. The ambiguity is broken at second order in the angle and field of view, which is the information a calibrated two-view method uses. For an observer that must also estimate the focal length it remains in this rig. Two cameras equidistant from a pivot with optical axes meeting there are singular for two-view focal self-calibration~\cite{sturm2001}, leaving a family of reconstructions that fit the same image correspondences. In our noise-free simulation of the rig, the member of this family with relief gain 1 has a focal length 0.71 times the true one at $\alpha=0.5$ and 1.45 times at $\alpha=2$ (baseline ratios 0.70 and 1.47, rotation errors $4.6^\circ$ and $7.0^\circ$). The control is given the focal length; Section~\ref{sec:given} gives it to the models.

\paragraph{Triangulating control.} We run SIFT matching~\cite{lowe2004}, a RANSAC essential matrix with the known intrinsics~\cite{nister2004}, pose recovery and triangulation on the first two views of each stimulus, and compute the same gain from the triangulated depths. Its role is only to show that the stimuli carry the altered relief in a form a standard method can read. For the flat poster the calibrated problem has a two-fold planar solution and was unstable at our matching noise, so the control is evaluated for $\alpha\ge0.5$.

\paragraph{Models and data.} VGGT-1B~\cite{vggt} (depth-and-camera output. The point head agrees to within 0.02 in gain and is omitted), \pithree{} and \pithree{}-X~\cite{pi3}, MapAnything~\cite{mapanything} and Depth Anything~3 large~\cite{da3}, with public weights and images only. Stimuli are built from NRGBD~\cite{nrgbd} (rendered indoor scenes with clean depth), 7-Scenes~\cite{sevenscenes} and TUM RGB-D~\cite{tum} (Kinect depth, with holes filled by the nearest valid value and a $5\times5$ median filter). Three NRGBD scenes (12 frames) were the development set. The remaining six NRGBD scenes (24 frames), one sequence of each 7-Scenes scene (28 frames) and six TUM sequences (24 frames) were held out.

\paragraph{Protocol.} After the development round we wrote down eight claims with numerical thresholds (P1--P8), one control (C) that a dataset must pass to be interpreted, the exclusion rule (frames with too little relief or too little valid depth: 1 of 24, 4 of 28 and 0 of 24 frames), the primary cell ($\theta=16^\circ$, two views) and the statistic (median over source frames, with a 95\% bootstrap interval over frames). A claim counts as confirmed if, on each held-out set, at least four of the five models pass it. The four need not be the same models on every set (the rule's original wording and commit timestamp are in the supplementary material). Because frames share scenes, we also computed scene-cluster bootstrap intervals. For the primary weight they are at most 0.05 wider and reach the same verdicts (listed in the supplementary material). The analysis script was committed before the held-out runs and was run once on NRGBD and 7-Scenes. TUM RGB-D was added afterwards as a replication, under an addendum written before any model was run on it, with the same claims, thresholds and script. The given-cameras and framed-poster experiments were preregistered after that, with outcome labels and the reading of each possible outcome fixed in advance, and run on the same three held-out sets. Each model is deterministic, so the variation is across frames.

\section{Results}
\label{sec:results}

\begin{figure*}[t]
\centering
\includegraphics[width=0.9\linewidth]{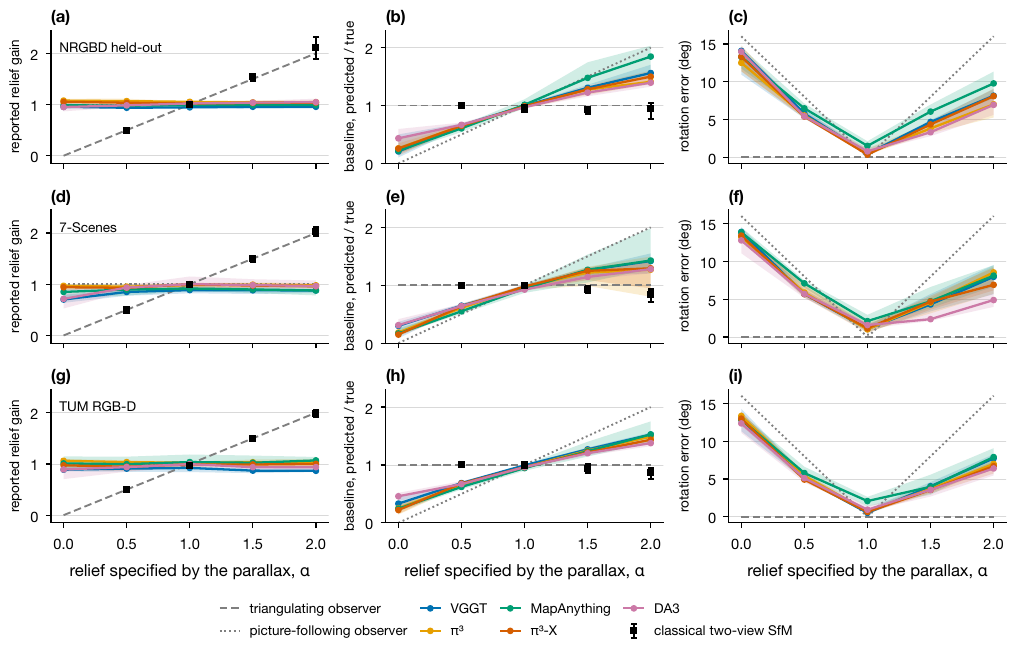}
\caption{\textbf{Relief changes little while camera estimates change on the orbit rig.} Two views at $16^\circ$ on held-out NRGBD / 7-Scenes / TUM (23 / 24 / 24 frames). Medians and 95\% bootstrap bands. Left: relief gain remains near 1; classical SfM recovers the imposed relief (squares, excluding the poster). Middle and right: baseline and rotation responses compared with the first-order picture-following observer (dotted, Eq.~\eqref{eq:basrelief}).}
\label{fig:response}
\end{figure*}

\begin{table*}[t]
\centering
\caption{\textbf{Preregistered claims on held-out data.} Medians over source frames at $\theta=16^\circ$ (two views unless stated). N = NRGBD held-out (23 frames), 7 = 7-Scenes (24 frames), T = TUM RGB-D (24 frames, added as a replication under an addendum). Underlined cells fail the stated threshold. Seven claims pass the per-set rule (at least four of five models on each set). P5 does not. P7 is the closest call. On 7-Scenes Depth Anything~3 passes at 0.704 against the 0.70 threshold while VGGT fails (0.690), and on TUM Depth Anything~3 fails, so no four models pass P7 on all three sets at once. Classical control C: gain 0.49 / 1.00 at $\alpha=0.5$ / 1 and 1.00 for the noise texture on NRGBD, 0.50 / 0.99 and 1.00 on 7-Scenes, 0.50 / 0.98 and 0.99 on TUM, with a fit on 83\%, 83\% and 75\% of frames.}
\label{tab:confirm}
\small
\setlength{\tabcolsep}{2.6pt}
\resizebox{\linewidth}{!}{%
\begin{tabular}{l l l rrr rrr rrr rrr rrr}
\toprule
 & & & \multicolumn{3}{c}{VGGT} & \multicolumn{3}{c}{\pithree{}} & \multicolumn{3}{c}{MapAnything} & \multicolumn{3}{c}{\pithree{}-X} & \multicolumn{3}{c}{DA3} \\
\cmidrule(lr){4-6}\cmidrule(lr){7-9}\cmidrule(lr){10-12}\cmidrule(lr){13-15}\cmidrule(lr){16-18}
 & Quantity & Passes if & N & 7 & T & N & 7 & T & N & 7 & T & N & 7 & T & N & 7 & T \\
\midrule
P1 & parallax weight $w$ & $<0.25$ & $-0.00$ & 0.04 & $-0.00$ & $-0.04$ & 0.02 & 0.02 & 0.00 & 0.03 & 0.03 & $-0.01$ & 0.02 & 0.04 & 0.08 & 0.10 & 0.02 \\
P6 & parallax weight, 8 views & $<0.25$ & 0.06 & 0.11 & 0.05 & 0.03 & 0.06 & 0.07 & 0.05 & 0.05 & 0.05 & 0.08 & 0.10 & 0.12 & 0.23 & \fail{0.36} & 0.20 \\
\midrule
P2 & baseline ratio, $\alpha=0.5$ & $<0.85$ & 0.66 & 0.65 & 0.69 & 0.65 & 0.61 & 0.66 & 0.61 & 0.55 & 0.62 & 0.65 & 0.64 & 0.68 & 0.67 & 0.64 & 0.67 \\
   & baseline ratio, $\alpha=2$ & $>1.20$ & 1.56 & 1.42 & 1.53 & 1.41 & 1.27 & 1.49 & 1.85 & 1.43 & 1.53 & 1.50 & 1.29 & 1.44 & 1.39 & 1.28 & 1.38 \\
   & rotation error, poster (deg) & $>8$ & 14.1 & 13.9 & 12.9 & 12.5 & 13.2 & 13.3 & 13.3 & 13.9 & 12.8 & 13.3 & 13.4 & 13.0 & 14.0 & 12.8 & 12.3 \\
\midrule
P3 & gain, noise texture, $\alpha=1$ & $<0.30$ & $-0.00$ & $-0.00$ & $-0.00$ & 0.03 & 0.02 & 0.02 & 0.02 & $-0.01$ & $-0.01$ & 0.09 & 0.04 & 0.04 & \fail{0.39} & 0.16 & \fail{0.38} \\
   & gain, scrambled image, $\alpha=1$ & $<0.30$ & 0.02 & 0.02 & 0.02 & 0.02 & 0.02 & 0.01 & $-0.00$ & $-0.01$ & $-0.00$ & 0.05 & 0.03 & 0.01 & 0.28 & 0.16 & 0.19 \\
P4 & swap: image minus geometry weight & $>0.5$ & 0.91 & 0.63 & 0.81 & 1.02 & 0.84 & 0.93 & 0.93 & 0.76 & 1.00 & 1.00 & 0.84 & 0.91 & 0.85 & 0.59 & 0.59 \\
P7 & local conflict: gain inside, $\alpha=0$ & $>0.70$ & 0.92 & \fail{0.69} & 0.89 & 1.04 & 0.94 & 0.97 & 0.98 & 0.76 & 0.97 & 1.00 & 0.88 & 0.91 & 0.82 & 0.70 & \fail{0.45} \\
\midrule
P8 & rotation only: baseline / depth & $<0.02$ & 0.002 & 0.003 & 0.003 & 0.005 & 0.007 & 0.004 & 0.007 & 0.009 & 0.011 & 0.003 & 0.008 & 0.004 & 0.004 & 0.006 & 0.004 \\
P5 & confidence lower on poster (frames) & $\ge80\%$ & 100\% & 96\% & 100\% & 100\% & \fail{67\%} & 92\% & \fail{65\%} & \fail{75\%} & \fail{75\%} & 100\% & \fail{75\%} & 96\% & 100\% & 92\% & 100\% \\
\bottomrule
\end{tabular}}
\end{table*}

\subsection{The control: the parallax can be read}
\label{sec:control}

On the held-out stimuli the classical pipeline returns a usable fit on 83\%, 83\% and 75\% of source frames for NRGBD, 7-Scenes and TUM, respectively. On these frames, its median gains are 0.49, 0.50 and 0.50 at $\alpha=0.5$, and 1.00, 0.99 and 0.98 at $\alpha=1$. At $\alpha=1.5$ the gains are 1.54, 1.50 and 1.50, rising to 2.11, 2.03 and 1.98 at $\alpha=2$. For the noise texture at $\alpha=1$, the gains are 1.00, 1.00 and 0.99. Its baseline ratio stays near 1 (Figure~\ref{fig:response}, middle column). The control passes its preregistered criterion on all three sets, so all are interpreted. The rendered views carry the altered relief, at the image resolution the models see, in a form that feature matching and triangulation recover within a few percent. Restricting the models to the frames on which the classical pipeline returns a fit changes their median gains by at most 0.02 at every $\alpha$ on every set.

\subsection{Reported shape does not follow the parallax}
\label{sec:weight}

Figure~\ref{fig:response} (left column) gives the main result. For two views on a $16^\circ$ orbit, the reported relief gain of every model stays between 0.94 and 1.08 on NRGBD across the whole range from poster to doubled relief. The per-frame parallax weight has medians between $-0.04$ and $0.08$ on NRGBD, between 0.02 and 0.10 on 7-Scenes and between $-0.00$ and 0.04 on TUM (P1, all five models pass on all three sets; Table~\ref{tab:confirm}). A poster of a room is reported as a room. Eight views raise the weight a little, to at most 0.12 for VGGT, \pithree{}, MapAnything and \pithree{}-X. Depth Anything~3 reaches 0.23 on NRGBD, 0.20 on TUM and 0.36 on 7-Scenes, where it fails the threshold (P6, confirmed with four models).

The low weight is not a rejection of large conflicts only. On the development frames we swept $\alpha$ from 0.6 to 1.4 in steps of 0.1. The local slope of gain on $\alpha$ between 0.8 and 1.2 is 0.04--0.12 for all five models at $16^\circ$ with two views, no steeper near the true scene than the full-range slope would suggest. We had expected a model that follows parallax when it roughly agrees with the picture. The data do not support that reading.

\subsection{Camera errors on the orbit rig}
\label{sec:cameras}

On the orbit rig, camera estimates change systematically as the scene relief changes, even though predicted relief remains nearly fixed (Figure~\ref{fig:response}, middle and right columns). On the true scene the predicted baseline ratio is 0.97--1.01 and the rotation error $0.4^\circ$--$1.5^\circ$ on NRGBD. Across the three sets, for the half-relief scene the baseline shrinks to 0.55--0.69, for the doubled relief it grows to 1.27--1.85, and for the poster the rotation error is $12.3^\circ$--$14.1^\circ$ on a $16^\circ$ orbit (P2, all five models pass on all three sets). These trends are consistent with the picture-following observer of Eq.~\eqref{eq:basrelief}, which predicts a baseline proportional to $\alpha$ and a rotation error of $|1-\alpha|\theta$. The agreement is close for flattened scenes and looser for exaggerated ones, where the measured baseline and rotation error fall short of the first-order prediction.

Two further observations fit this account. The output becomes less self-consistent. The median 3D gap between corresponding pixels of the two views rises from 0.4--1.0\% of scene depth on the true scene to 1.5--2.7\% on the poster (NRGBD). And with rotation-only views every model reports a baseline of at most 1.1\% of scene depth (P8, all pass). The cameras track the image motion, consistent with the epipolar structure found in these models' attention~\cite{bratulic2025}. The reported shape does not.

\subsection{No picture, no recovered relief}
\label{sec:nopicture}

\begin{figure*}[t]
\centering
\includegraphics[width=0.9\linewidth]{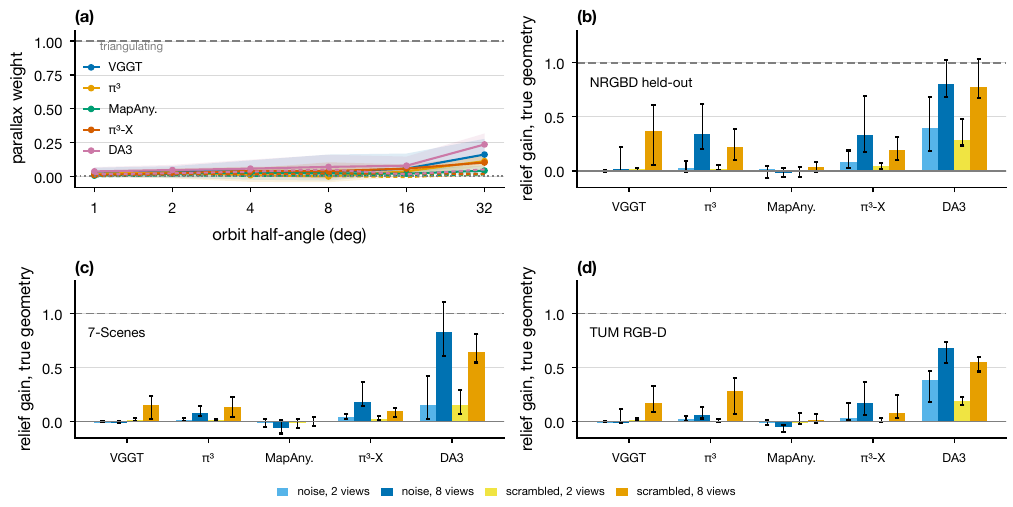}
\caption{\textbf{Extra views help some models recover relief.} (a) Parallax weight versus orbit angle on 12 development frames, with two views (dashed) or eight (solid, 95\% bands). (b--d) Gain on true held-out geometry with noise or shuffled-block texture at $16^\circ$. Bars show medians and 95\% intervals. Classical noise-texture gains are 0.99--1.00. Depth Anything~3 improves with eight views; VGGT and MapAnything remain near zero.}
\label{fig:reliability}
\end{figure*}

The relief experiment places geometric evidence in conflict with a recognizable scene. We next test whether models recover relief when the texture no longer depicts that scene. The geometry is the true scene, the views are exact, the classical pipeline reports a gain of 0.99--1.00, and the picture no longer specifies the relief. Such a texture is not neutral (it is what a flat, uniformly textured surface looks like), so the claim is only that the imposed relief is weakly reflected in the output. From two views, VGGT, \pithree{}, MapAnything and \pithree{}-X report gains between $-0.01$ and 0.09 for both textures on all three sets (Figure~\ref{fig:reliability}b--d, P3). Their predicted depth recovers little of the scene's relief. A zero gain does not by itself mean a flat prediction, so we also fit each cloud to the family of relief-scaled scenes by a similarity transform. The best relief is 0.00--0.11 for these four models, with an RMS residual after alignment of 4--9\% of scene depth for \pithree{}, \pithree{}-X and MapAnything on the scrambled image (close to a plane, compared with 3--6\% on unaltered scenes), 7--17\% for VGGT on the scrambled image, and 18--26\% for VGGT and MapAnything on the noise texture, whose clouds are structured but unrelated to the scene. Depth Anything~3 reports 0.39 and 0.38 for the noise texture on NRGBD and TUM, failing the threshold there, and 0.16--0.28 elsewhere. With eight views it recovers most of the relief (0.68--0.83 for noise, 0.55--0.78 for the scrambled image). \pithree{} and \pithree{}-X recover part of it (0.06--0.34). VGGT and MapAnything stay at zero gain for the noise texture ($-0.06$ to 0.02).

The swap condition confirms the dependence from the other side. With the image of one scene on the geometry of another, the regression weight of predicted log depth on the depth of the pictured scene is 0.63--1.05 and on the depth of the actual geometry 0.00--0.14 (P4, all pass). The local-conflict test asks whether an unchanged surround corrects the altered region. With the central 40\% of the view flattened and the rest true, the gain inside the region stays at 0.82--1.04 on NRGBD, 0.69--0.94 on 7-Scenes and 0.89--0.97 on TUM for four models with two views (P7, VGGT falls just under the 0.70 threshold on 7-Scenes, and Depth Anything~3 is at 0.45 on TUM). Depth Anything~3 again behaves differently with eight views, where the gain inside the region drops to 0.21, 0.14 and 0.03.

\subsection{What more evidence changes}
\label{sec:more}

Cue-combination theory predicts that a cue gains weight as it becomes more reliable~\cite{ernst2002}, and parallax becomes more reliable with a wider orbit and more views. On the development frames (exploratory, Figure~\ref{fig:reliability}a) the weight stays below 0.1 from $1^\circ$ to $16^\circ$ for every model and view count. At $32^\circ$ with eight views it reaches 0.24 for Depth Anything~3 and 0.04--0.16 for the others. Halving the image width to 252\,px does not change the pattern.

\subsection{What the models do not report}
\label{sec:conf}

We preregistered that mean confidence would be higher on the true scene than on the poster in at least 80\% of frames. This holds for VGGT and Depth Anything~3 on all three sets, but fails for MapAnything on all three and for \pithree{} and \pithree{}-X on 7-Scenes (65--75\% of frames), so the claim (P5) is not confirmed. This mean-confidence test does not provide a consistent conflict signal across models and datasets.

A development impression that rotation-only views help as much as orbit views did not replicate on held-out data. We make no claim about why additional views help.

\subsection{Is it missing calibration? Given cameras}
\label{sec:given}

\begin{table}[t]
\centering
\caption{\textbf{True poses improve relief responses more than intrinsics alone.} Orbit rig unless stated, $16^\circ$, NRGBD\,/\,7-Scenes\,/\,TUM, for the three models that accept camera input (K: true intrinsics). $w$: parallax weight (1 for a triangulating method). Rot.: rotation error of the output cameras on the poster. Depth Anything~3 returns its images-only output when given intrinsics alone.}
\label{tab:given}
\footnotesize
\setlength{\tabcolsep}{2pt}
\begin{tabular}{@{}l ccc@{}}
\toprule
 & \pithree{}-X & MapAnything & DA3 \\
\midrule
$w$, images & $-$.01/.02/.04 & .00/.03/.03 & .08/.10/.02 \\
$w$, K & .06/.04/.09 & .02/.07/.09 & .08/.10/.02 \\
$w$, K, non-singular rig & .07/.04/.10 & .03/.09/.14 & --- \\
$w$, K+poses & .08/.10/.15 & .15/.41/.55 & .29/.48/.61 \\
$w$, K+poses, 8 views & .24/.29/.32 & .31/.51/.73 & .61/.85/.83 \\
\midrule
Rot.\ ($^\circ$), K & 13.5/13.6/12.4 & 13.1/13.1/12.7 & 14.0/12.8/12.3 \\
Rot.\ ($^\circ$), K+poses & 4.1/3.2/2.5 & 0.6/0.5/0.5 & 2.6/1.3/1.2 \\
\midrule
Noise gain, K+poses & .38/.21/.14 & $-$.03/$-$.04/$-$.01 & .68/.58/.71 \\
\quad 8 views & .70/.54/.47 & $-$.03/$-$.01/$-$.03 & .92/.94/.92 \\
\bottomrule
\end{tabular}
\end{table}

The classical control uses known intrinsics. The images-only models must estimate them. On the orbit rig, focal-length ambiguity allows different reconstructions to explain the images (Section~\ref{sec:method}). Retaining the pictured relief could therefore reflect a prior resolving a genuine ambiguity. To distinguish this explanation from weak responsiveness to geometry, we test conditions that remove the ambiguity. We first hand the true cameras to the three models whose released interfaces accept them, through each release's own conditioning path, and then repeat the experiment on a rig that is not singular. We fixed three outcome labels in advance. A median weight below 0.25 is labelled \emph{picture}, a weight above 0.75 is labelled \emph{parallax}, and an intermediate weight is labelled \emph{mixed}.

With the true intrinsics, all three models are in the picture band on all three sets (Table~\ref{tab:given}), so an unknown lens is not the explanation. For Depth Anything~3 this mode returns its images-only output, so the statement rests on the other two models. Both consume the input. The focal length implied by their output points is within 1\% of the supplied one. Their cameras nevertheless still absorb the conflict (poster rotation error $12^\circ$--$14^\circ$), which with a known lens no longer explains the images. With the true poses as well, the manipulation takes effect (rotation error below $0.6^\circ$ and baseline ratio 0.99--1.00 on the true scene for every model and set) and the output cameras now follow the input on the poster too, to within $0.5^\circ$--$4.1^\circ$. The shape follows only in part. \pithree{}-X stays in the picture band on every set (0.08--0.15). MapAnything and Depth Anything~3 move to the mixed band on the two real-sensor sets (0.41--0.61) and less far on NRGBD (0.15 and 0.29). No model reaches the parallax band with two views. By the preregistered rule the verdict is ``mixed, per model''. With eight views and true poses Depth Anything~3 does reach it on 7-Scenes and TUM (0.85 and 0.83), and recovers a surface with uninformative texture (0.92--0.94), while MapAnything still recovers none of the noise-textured relief.

\begin{table}[t]
\centering
\caption{\textbf{Weak relief responses persist on the non-singular rig.} Two views on the held-out frames. Entries summarize the reported ranges across model--dataset cells or datasets. They are not confidence intervals. The classical pipeline estimates focal length from the images.}
\label{tab:nonsingular}
\small
\setlength{\tabcolsep}{4pt}
\begin{tabular}{@{}lr@{}}
\toprule
Quantity & Reported range \\
\midrule
Images-only $w$, five models, three sets & 0.02--0.11 \\
True-intrinsics $w$, $\pi^3$-X and MapAnything & 0.03--0.14 \\
\midrule
Classical gain, $\alpha=0.5$ & 0.48--0.52 \\
Classical gain, $\alpha=1$ & 0.97--1.02 \\
Classical gain, $\alpha=1.5$ & 1.50--1.52 \\
Classical gain, $\alpha=2$ & 1.94--2.07 \\
Classical focal-length error & within 5\% \\
\bottomrule
\end{tabular}
\end{table}

\paragraph{A non-singular rig.} Under an addendum written before the runs, we repeated the two-view experiment on the same held-out frames with the added camera at 1.2 times the pivot distance and a skew optical axis. Here the focal length is identifiable. An \emph{uncalibrated} classical pipeline (fundamental matrix, focal length by self-calibration) recovers the altered relief and focal length (Table~\ref{tab:nonsingular}), while on the orbit its focal estimate is arbitrary. The models remain weakly responsive. Images-only weights are 0.02--0.11 for all five on all three sets (confirmed), and with the true intrinsics \pithree{}-X and MapAnything stay in the picture band (Table~\ref{tab:given}). The claim that the cameras absorb the conflict on this rig as on the orbit passed on NRGBD and TUM but not on 7-Scenes (three of five models), so it is not confirmed. The focal lengths implied by the models' outputs give a mixed answer on the orbit. At $\alpha=2$ they are 0.88--1.24 times the truth compared with 1.45 in our noise-free simulation, but at $\alpha=0.5$ they move towards the simulated value of 0.71 in 12 of 15 model--set cells (0.75--0.87). Part of the orbit result for $\alpha<1$ is thus compatible with resolving the ambiguity by a prior. The non-singular rig and the given-intrinsics condition, where no such ambiguity exists, show the same weights.

Camera information therefore has different effects. True intrinsics leave response slopes low, while true poses improve them in some models. Even with both, no tested model fully tracks the imposed relief with two views. When the cameras are pinned to within $0.5^\circ$--$4.1^\circ$, their ability to absorb the conflict is reduced and cross-view inconsistency remains. In the two cells where a model stays in the picture band with accurately pinned cameras, the 3D gap between corresponding pixels of the two views on the poster is 3.3 and 6.1 times its value on the true scene (preregistered as at least twice and confirmed in both).

\section{Real photographs and the effect of a frame}
\label{sec:frame}

\begin{table}[t]
\centering
\caption{\textbf{A frame suppresses pictured relief in both posters and rendered windows.} Relief gain inside the framed region with eight views at $16^\circ$, frame and wall visible in every view, on NRGBD / 7-Scenes / TUM (18, 24 and 24 frames after the preregistered exclusions). Low gain indicates little recovery of the pictured relief, not necessarily a planar output. Plane residuals were not computed here. The target gain is 0 for the poster and 1 for the window. The classical pipeline gives 0.98 / 0.99 / 0.98 for the window from two views.}
\label{tab:frame}
\footnotesize
\setlength{\tabcolsep}{4pt}
\begin{tabular}{@{}l ccc@{}}
\toprule
 & framed poster & window & one framed image \\
\midrule
VGGT & .10/.04/.02 & .12/.07/.13 & .80/.68/.76 \\
\pithree{} & .18/.55/.11 & .80/.78/.88 & .93/.89/.99 \\
MapAnything & .07/$-$.07/.01 & .40/$-$.04/.03 & .38/1.00/.96 \\
\pithree{}-X & $-$.02/.07/.03 & .21/.19/.43 & .86/.85/.92 \\
DA3 & .01/.00/.00 & .43/$-$.01/.27 & .42/.01/.06 \\
\bottomrule
\end{tabular}
\end{table}

\paragraph{Real photographs.} The rendered stimuli isolate the cues. They do not say how often the failure occurs in photographs. As an exploratory check we took the 17 viewpoint sequences of HPatches~\cite{hpatches} in which a single flat picture of a 3D scene fills the frame (selected after a first analysis). From one image every model reports relief on 6--12 of them. With six real images the median picture is within 0.4\% of a plane for four of the five models (2.5\% for MapAnything). So real views mostly lead to the right answer for real flat pictures, in apparent contrast to the rendered poster. A few borderless prints resist.

\paragraph{Does a frame help?} Unlike our rendered poster, real oblique photographs can show a print's border and the surrounding wall. We added a frame and wall to the renders and preregistered two possible outcomes. The frame could suppress pictured relief only for the poster, as its geometry requires. It could also suppress relief for a scene viewed through the same frame. The latter would show that the frame affects depth without reliably distinguishing the two geometries.

Table~\ref{tab:frame} shows the second outcome. With the frame visible in all eight views, four models report gains of at most 0.10 for the poster on every dataset. \pithree{} gives 0.11--0.55. Those same four models also suppress relief in the rendered window condition (gains $-0.04$ to 0.43), where the target is 1 and the classical pipeline gives 0.98--0.99. Only \pithree{} retains most of the window's relief (0.78--0.88). Depth Anything~3 already gives low gains from a single framed image on the real-sensor datasets. For MapAnything and \pithree{}-X, low poster gains coexist with rotation errors of $11^\circ$--$15^\circ$. When the frame appears only in the added views, the poster response varies across models, while every model retains most of the window's relief (0.74--1.05).

These gains support an effect of visual context on depth, but do not establish planar outputs. The real photographs show that the borderless rendered-poster failure does not describe all pictures. Whether real scenes viewed through door or window frames show the opposite error remains untested.

\section{Discussion}
\label{sec:discussion}

\paragraph{A behavioural account.} On the orbit rig, the joint depth and camera responses fit a first-order bas-relief account in which camera estimates partly accommodate the conflict between pictured relief and image motion. This camera pattern is less consistent on the non-singular rig, although the weak relief response persists. True poses shift shape towards the physical scene in some models and reduce the remaining cross-view inconsistency. These are properties of the outputs, not evidence for a particular sequence of internal computations.

\paragraph{Limitations.} The stimuli are rendered from single RGB-D frames, with a continuous surface that stretches at depth edges. We exclude those pixels and the poster has none, but views of exaggerated scenes look less natural, and results at $\alpha>1$ should be weighted accordingly. All scenes are indoor, at one field of view. The third held-out set was added after the first two were analysed. The wide-orbit, small-grid and HPatches analyses are exploratory. The given-cameras experiment covers the three models that accept camera input. The framed-poster result rests on one frame design (18 of 24 NRGBD frames survive its exclusion rule). Intervals are over source frames, several of which share a scene. Scene-cluster intervals reach the same verdicts. The five models are not independent. \pithree{} is initialised from VGGT's weights~\cite{pi3}, and \pithree{}-X is a later release of \pithree{}; DUSt3R and MASt3R are not tested. The orbit is singular for focal-length self-calibration (Section~\ref{sec:method}). The non-singular rig covers two views and one geometry. Nothing here says that a feed-forward architecture cannot use parallax for shape, only that from two views without camera input these five assign it little weight, and that poses and views release part of it.

\section{Conclusion}

Two-view relief predictions remain strongly tied to pictured content, even with supplied intrinsics or a non-singular camera rig. On the orbit rig, camera errors follow a first-order bas-relief account. This pattern is less general than the depth result. True poses and additional views help some models, especially Depth Anything~3. These tests measure whether predicted shape responds to physical geometry, beyond accuracy on scenes where appearance and geometry agree.

\section*{LLM Usage Statement}
Anthropic Claude was used in an agentic research workflow to propose experimental designs and preregistered claims, write rendering and evaluation code, run and monitor experiments, analyze logged results, prepare plots, retrieve related work, and draft the manuscript. The authors directed the research, approved compute use, and reviewed and verified the results and text. OpenAI Codex assisted with manuscript review, literature checking, revision, language polishing, and figure layout. These editing passes used existing results and did not run new experiments. The authors take responsibility for all claims, citations, results, and submitted content.


{\small
\begin{thebibliography}{99}

\bibitem{nrgbd} D. Azinovi\'c, R. Martin-Brualla, D. B. Goldman, M. Nie{\ss}ner, and J. Thies. Neural RGB-D surface reconstruction. In \emph{CVPR}, 2022.

\bibitem{hpatches} V. Balntas, K. Lenc, A. Vedaldi, and K. Mikolajczyk. HPatches: A benchmark and evaluation of handcrafted and learned local descriptors. In \emph{CVPR}, 2017.

\bibitem{stereoanywhere} L. Bartolomei, F. Tosi, M. Poggi, and S. Mattoccia. Stereo Anywhere: Robust zero-shot deep stereo matching even where either stereo or mono fail. In \emph{CVPR}, 2025.

\bibitem{belhumeur1999} P. N. Belhumeur, D. J. Kriegman, and A. L. Yuille. The bas-relief ambiguity. \emph{IJCV}, 35(1):33--44, 1999.

\bibitem{bratulic2025} J. Bratuli\'c, S. Mittal, T. Brox, and C. Rupprecht. On geometric understanding and learned priors in feed-forward 3D reconstruction models. arXiv:2512.11508, 2025.

\bibitem{ernst2002} M. O. Ernst and M. S. Banks. Humans integrate visual and haptic information in a statistically optimal fashion. \emph{Nature}, 415:429--433, 2002.

\bibitem{geirhos2019} R. Geirhos, P. Rubisch, C. Michaelis, M. Bethge, F. A. Wichmann, and W. Brendel. ImageNet-trained CNNs are biased towards texture; increasing shape bias improves accuracy and robustness. In \emph{ICLR}, 2019.

\bibitem{julesz1960} B. Julesz. Binocular depth perception of computer-generated patterns. \emph{Bell System Technical Journal}, 39(5):1125--1162, 1960.

\bibitem{mapanything} N. Keetha, N. M\"uller, J. Sch\"onberger, et al. MapAnything: Universal feed-forward metric 3D reconstruction. arXiv:2509.13414, 2025.

\bibitem{landy1995} M. S. Landy, L. T. Maloney, E. B. Johnston, and M. Young. Measurement and modeling of depth cue combination: In defense of weak fusion. \emph{Vision Research}, 35(3):389--412, 1995.

\bibitem{widerviews} D. Li, K. Gao, Q. Wu, H. Chomko, J. S. Zelek, and J. Li. When wider views fail: Stress-testing feed-forward 3D reconstruction. arXiv:2609.24839, 2026.

\bibitem{da3} H. Lin, S. Chen, J. H. Liew, et al. Depth Anything 3: Recovering the visual space from any views. arXiv:2511.10647, 2025.

\bibitem{lowe2004} D. G. Lowe. Distinctive image features from scale-invariant keypoints. \emph{IJCV}, 60(2):91--110, 2004.

\bibitem{mirage} H. Nguyen, X. Xu, and X. Huang. The 3D mirage: Probing and taming 3D hallucinations. arXiv:2512.15423, 2025.

\bibitem{nister2004} D. Nist\'er. An efficient solution to the five-point relative pose problem. \emph{IEEE TPAMI}, 26(6):756--770, 2004.

\bibitem{sevenscenes} J. Shotton, B. Glocker, C. Zach, S. Izadi, A. Criminisi, and A. Fitzgibbon. Scene coordinate regression forests for camera relocalization in RGB-D images. In \emph{CVPR}, 2013.

\bibitem{sturm2001} P. Sturm. On focal length calibration from two views. In \emph{CVPR}, 2001.

\bibitem{tum} J. Sturm, N. Engelhard, F. Endres, W. Burgard, and D. Cremers. A benchmark for the evaluation of RGB-D SLAM systems. In \emph{IROS}, 2012.

\bibitem{szeliski1997} R. Szeliski and S. B. Kang. Shape ambiguities in structure from motion. \emph{IEEE TPAMI}, 19(5):506--512, 1997.

\bibitem{vggtknow} A. Thirumani Srinivasan and D. Nordstr\"om. Does VGGT know what it does not know? arXiv:2610.35806, 2026.

\bibitem{vandijk2019} T. van Dijk and G. de Croon. How do neural networks see depth in single images? In \emph{ICCV}, 2019.

\bibitem{vggt} J. Wang, M. Chen, N. Karaev, A. Vedaldi, C. Rupprecht, and D. Novotny. VGGT: Visual geometry grounded transformer. In \emph{CVPR}, 2025.

\bibitem{dust3r} S. Wang, V. Leroy, Y. Cabon, B. Chidlovskii, and J. Revaud. DUSt3R: Geometric 3D vision made easy. In \emph{CVPR}, 2024.

\bibitem{pi3} Y. Wang, J. Zhou, et al. $\pi^3$: Permutation-equivariant visual geometry learning. In \emph{ICLR}, 2026.

\bibitem{illusion3d} C. Yao, Z. Liu, J. Zeng, L. Yu, Y. Wu, and Y. Jia. 3D visual illusion depth estimation. In \emph{NeurIPS}, 2025.

\bibitem{zou2026} Z. Zou and P. Marttinen. Seeing depth but choosing cues in vision-language models. arXiv:2610.17976, 2026.

\end{thebibliography}
}
\end{document}